\documentclass[journal,comsoc]{IEEEtran}
\usepackage[T1]{fontenc}
\usepackage{amsmath,amssymb,amsfonts}
\usepackage{graphicx,overpic,xcolor}
\usepackage{booktabs,tabularx,array}
\usepackage[caption=false,font=footnotesize]{subfig}
\usepackage{algorithm,algpseudocode}
\usepackage{cite}
\usepackage{placeins,xurl}
\usepackage[hidelinks]{hyperref}
\hypersetup{pdftitle={Wireless-aware Token Merging for Efficient Transformer-based Foundation Models},
 pdfauthor={Omar Erak, Omar Alhussein, Fang Fang},
 pdfsubject={Training-free wireless-aware token merging for efficient foundation model inference},
 pdfkeywords={wireless foundation models, token merging, WiCoM, inference}}
\newtheorem{proposition}{Proposition}
\let\OriginalBibliography\thebibliography
\renewcommand{\thebibliography}[1]{\OriginalBibliography{#1}\interlinepenalty=10000}
\newcommand{\WiCoMAlpha}{1.0}
\newcommand{\WiCoMEpsilon}{10^{-6}}
\newcommand{\DeclareResultSD}[2]{\expandafter\def\csname WiCoMSD@#1\endcsname{#2}}
\newcommand{\ResultWithSD}[2]{\ensuremath{#1\,\pm\,\csname WiCoMSD@#2\endcsname}}
\DeclareResultSD{pos.full.0}{0.0021}
\DeclareResultSD{pos.tome.4}{0.0043}
\DeclareResultSD{pos.pitome.4}{0.0039}
\DeclareResultSD{pos.wicom.4}{0.0039}
\DeclareResultSD{pos.tome.8}{0.0045}
\DeclareResultSD{pos.pitome.8}{0.0045}
\DeclareResultSD{pos.wicom.8}{0.0047}
\DeclareResultSD{pos.tome.12}{0.0078}
\DeclareResultSD{pos.pitome.12}{0.0074}
\DeclareResultSD{pos.wicom.12}{0.0077}
\DeclareResultSD{pos.tome.16}{0.0092}
\DeclareResultSD{pos.pitome.16}{0.0091}
\DeclareResultSD{pos.wicom.16}{0.0091}
\DeclareResultSD{pos.tome.20}{0.0110}
\DeclareResultSD{pos.pitome.20}{0.0119}
\DeclareResultSD{pos.wicom.20}{0.0108}
\DeclareResultSD{has.full.0}{0.09}
\DeclareResultSD{rfs.full.0}{0.58}
\DeclareResultSD{has.tome.4}{0.10}
\DeclareResultSD{rfs.tome.4}{0.63}
\DeclareResultSD{has.pitome.4}{0.10}
\DeclareResultSD{rfs.pitome.4}{0.65}
\DeclareResultSD{has.wicom.4}{0.09}
\DeclareResultSD{rfs.wicom.4}{0.63}
\DeclareResultSD{has.tome.8}{0.10}
\DeclareResultSD{rfs.tome.8}{0.69}
\DeclareResultSD{has.pitome.8}{0.09}
\DeclareResultSD{rfs.pitome.8}{0.68}
\DeclareResultSD{has.wicom.8}{0.10}
\DeclareResultSD{rfs.wicom.8}{0.65}
\DeclareResultSD{has.tome.12}{0.12}
\DeclareResultSD{rfs.tome.12}{0.82}
\DeclareResultSD{has.pitome.12}{0.13}
\DeclareResultSD{rfs.pitome.12}{0.85}
\DeclareResultSD{has.wicom.12}{0.10}
\DeclareResultSD{rfs.wicom.12}{0.79}
\DeclareResultSD{has.tome.16}{0.15}
\DeclareResultSD{rfs.tome.16}{0.93}
\DeclareResultSD{has.pitome.16}{0.13}
\DeclareResultSD{rfs.pitome.16}{0.89}
\DeclareResultSD{has.wicom.16}{0.11}
\DeclareResultSD{rfs.wicom.16}{0.83}
\DeclareResultSD{has.tome.20}{0.16}
\DeclareResultSD{rfs.tome.20}{1.09}
\DeclareResultSD{has.pitome.20}{0.13}
\DeclareResultSD{rfs.pitome.20}{1.12}
\DeclareResultSD{has.wicom.20}{0.14}
\DeclareResultSD{rfs.wicom.20}{1.03}
\DeclareResultSD{ablation.column.pos}{0.0083}
\DeclareResultSD{ablation.column.has}{0.15}
\DeclareResultSD{ablation.row.pos}{0.0082}
\DeclareResultSD{ablation.row.has}{0.13}
\DeclareResultSD{ablation.norm.pos}{0.0082}
\DeclareResultSD{ablation.norm.has}{0.14}
\DeclareResultSD{ablation.lap.pos}{0.0080}
\DeclareResultSD{ablation.lap.has}{0.12}
\DeclareResultSD{ablation.rf.row}{0.67}
\DeclareResultSD{ablation.rf.score}{0.77}
\DeclareResultSD{ablation.rf.fusion}{0.80}

\begin{document}
\title{Wireless-aware Token Merging for Efficient Transformer-based Foundation Models}

\title{Structure-Preserving Graph Coarsening for Efficient Wireless Foundation Models}

\title{Graph-Aware Token Coarsening for Efficient Transformer-Based Wireless Foundation Models}

\author{
Omar Erak,~\IEEEmembership{Member,~IEEE},
Fang Fang,~\IEEEmembership{Senior Member,~IEEE}, and Omar Alhussein,~\IEEEmembership{Senior Member,~IEEE}

% , and Sami Muhaidat,~\IEEEmembership{Senior Member,~IEEE}

\thanks{Omar Erak and Omar Alhussein are with the  Intelligent Computing Networks and Sensing (ICONS) Centre,  College of Computing and Mathematical Sciences, Khalifa University, Abu Dhabi, UAE (e-mail: omarerak@ieee.org, omar.alhussein@ku.ac.ae).}

\thanks{Fang Fang and Omar Erak are with the Department of Electrical and Computer Engineering, and Fang Fang is also with the Department of Computer Science, Western University, London, ON N6A 3K7, Canada (e-mail: fang.fang@uwo.ca).}
}

\maketitle

\begin{abstract}
Wireless foundation models (WFMs) support Internet of Things (IoT) applications such as localization, sensing, and radio-frequency (RF) classification, but their dense token sequences make inference costly for resource-constrained devices. Token merging can reduce this cost, yet conventional feature-similarity-based methods do not explicitly preserve the graph-structured relationships induced by wireless measurement layouts and may overlook distinctive local features. We therefore propose Wireless-aware Coarsening and Merging (WiCoM), a training-free graph-based token coarsening framework that exploits sparse measurement graphs and local signal information to guide representation reduction. WiCoM constructs row-path graphs connecting neighboring tokens within the original patch grid and performs successive edge contractions while preserving contiguous original-patch support. For channel state information (CSI) inputs, a graph-Laplacian-guided merging rule favors pairs that resemble both each other and their neighbors, helping retain locally distinctive features. For RF waterfall images, a signal-aware variant uses patch intensity and contrast to prioritize background-like pairs, discourage merges across signal–background transitions, and give signal-like features greater weight during fusion. By reducing token sequences, WiCoM lowers both attention and feed-forward computation without modifying model weights. Experiments on positioning, human activity sensing,
and RF classification show improved performance--throughput
tradeoffs over ToMe and PiToMe. At 20 merges per block, encoder
computation decreases by $47.9\%$, while throughput
increases by up to $69.2\%$ relative to unmerged models.
At 16 merges per block, positioning error decreases by $10.5\%$
relative to PiToMe and $15.4\%$ relative to ToMe.
At 12 merges per block, sensing and RF mean per-class accuracy
exceed PiToMe by $1.01$ and $3.59$ percentage points, respectively.
\end{abstract}

\IEEEpeerreviewmaketitle

\section{Introduction}
\label{sec:introduction}

AI-native wireless systems need reusable learning models for a growing
range of tasks. Sixth-generation (6G) networks are
envisioned to combine connectivity, sensing, and edge intelligence for
digital twins and connected
autonomy~\cite{6GVision,mihai2022digital,lu2024integrated,mao2017survey,mefgouda2026llmbaseddigitaltwinintelligence}.
Deep learning supports this direction through advances in sensing,
localization, modulation recognition, channel estimation, and semantic
communication~\cite{hoydis2021toward,ayyalasomayajula2020deep,zhang2018automatic,soltani2019deep,11433452}.
However, adapting separate task-specific models becomes increasingly
demanding as modalities, environments, and objectives change. Wireless foundation models (WFMs) address this need by sharing
representations across tasks. Pretraining enables adaptation with
limited task-specific supervision~\cite{bommasani2021opportunities},
and advances in vision~\cite{awais2025foundation} have motivated its
extension to in-phase/quadrature (IQ) samples, channel state information
(CSI), channel impulse responses, and radio-frequency (RF)
spectrograms~\cite{11372716,aboulfotouh20256g}. A common backbone can
consequently support RF classification, activity sensing, positioning,
and channel estimation~\cite{11455140,xu2024large}. This reuse simplifies
model development, but deploying the adapted backbone still requires
efficient inference on resource-constrained devices.

Shortening the token sequence offers a direct way to reduce this
inference cost. Transformer-based WFMs repeatedly process dense
wireless inputs through attention and feed-forward networks (FFNs).
Attention matrix products scale quadratically with sequence length,
while projections and FFNs add substantial token-wise
computation~\cite{vaswani2017attention}. Reducing the sequence therefore
saves work in both sublayers, making token reduction attractive for
radios, sensing nodes, and gateways with limited computation, memory,
and latency budgets~\cite{11478444,erak2023accelerating}.

The spatial organization of wireless inputs is important
when deciding which tokens to merge. ToMe~\cite{bolya2023token} provides training-free
acceleration by combining tokens according to their learned
representations. However, feature similarity alone does not explicitly
account for where those tokens originate in the input grid.  CSI maps may
organize information across subcarriers, temporal samples,
or synthesized channel-feature dimensions, while RF
waterfall images organize frequency-related and temporal
content. These measurement layouts induce local
relationships that can be represented by sparse graphs,
where tokens form vertices and edges encode adjacency
along the original input grid. Graph-constrained coarsening
can exploit these relationships to preserve measurement
structure during representation reduction, rather than
relying solely on latent feature similarity.

Local signal context is also important for deciding which neighboring
regions to merge. Two CSI tokens may resemble each other yet stand out
from their surroundings, while adjacent RF patches may straddle a
signal/background transition. Thus, proximity alone leaves important
local differences unresolved. Moreover, each contraction changes the
regions represented by the remaining tokens, so the spatial constraint
and signal-dependent preference must remain meaningful across blocks.

Wireless-aware Coarsening and Merging (WiCoM)
performs training-free graph-based representation
coarsening within transformer-based WFMs. A sparse
row-path graph connects neighboring tokens within
each original row, and successive edge contractions
preserve contiguous groups of original patches.
Modality-specific rules guide merge selection and
feature aggregation on these evolving graphs.
For CSI, WiCoM-Lap combines pairwise similarity
with graph-Laplacian neighborhood residuals to
protect locally distinctive features. For RF waterfall
images, Signal-aware WiCoM (Sig-WiCoM) uses
intensity and contrast to favor background-like
pairs, discourage merges across signalness
transitions, and weight feature fusion. Unlike
learned graph encoders, WiCoM exploits the
measurement graph directly without additional
training. Contractions precede attention, reducing
both transformer sublayers' computation while
attention continues to exchange information
across rows.

The main contributions are:
\begin{itemize}
    \item \textbf{Structure-preserving graph coarsening:}
    We formulate token reduction as budgeted matching
    on sparse row-path graphs and contract selected
    edges before attention, preserving contiguous
    original-patch support across blocks. We establish
    structural properties, computational cost, and
    greedy approximation quality of this construction.

    \item \textbf{Graph-Laplacian-guided CSI coarsening:}
    WiCoM-Lap incorporates neighborhood residuals
    into edge scoring to distinguish redundant
    neighbors from locally distinctive features.
    Scores adapt to the evolving graph, while
    weighted fusion accounts for unequal support
    sizes and feature magnitudes.

    \item \textbf{Signal-aware RF graph coarsening:}
    Sig-WiCoM uses intensity and contrast to guide
    edge selection, feature aggregation, and signalness
    propagation. This favors background-like regions
    and preserves signal-related features without
    signal labels or a learned detector.

    \item \textbf{Evaluation across wireless tasks:}
    We demonstrate improved performance--throughput
    tradeoffs over ToMe and PiToMe in positioning,
    activity sensing, and RF classification without
    additional training. Ablations examine the
    effects of graph structure, modality-aware
    scoring, and feature fusion.
\end{itemize}

Sections~II--IV review related work and develop the model and method,
followed by the experiments and conclusion in Sections~V--VII. The
appendices provide additional proofs.

\section{Related Work}
\label{sec:related_work}

\subsection{Wireless Foundation Models and Efficient Deployment}
\label{subsec:related_wfms}

Wireless foundation models have broadened representation reuse from
channel tasks to heterogeneous modalities. Channel-focused models use
large-scale pretraining for representation and
prediction~\cite{alikhani2024large,liu2025wifo}.
WavesFM extends this reuse across sensing, communication, localization,
and RF classification with a shared transformer
backbone~\cite{aboulfotouh20256g}. Multimodal WFMs further combine raw
IQ and image-like inputs~\cite{aboulfotouh2026multimodalwirelessfoundationmodels},
alongside work on multimodal architectures, wireless-native pretraining,
and shared channel representations~\cite{xu2024large,chen2025towards,11455140}.
This expanding coverage makes shared-backbone inference cost relevant
across a growing range of wireless applications.

Model-level compression addresses this deployment cost
by reducing the resources needed for the WFM itself.
Tiny federated WFMs, for example, combine structured
pruning with federated fine-tuning~\cite{hallaq2025tiny}.
WiCoM targets the complementary sequence dimension
through graph-structured representation coarsening,
reducing token counts within an adapted backbone
while retaining its learned parameters. This connects
lightweight graph-based processing with efficient WFM
deployment in wireless IoT applications.

\subsection{Token Merging in Transformers}
\label{subsec:related_token_merging}

Transformer token reduction exploits representational redundancy to
avoid repeated computation. DynamicViT learns input-dependent token
sparsification~\cite{rao2021dynamicvit}, while EViT preserves
class-attentive tokens and fuses less-attended
ones~\cite{liang2022evit}. ToMe makes merging available without
retraining through similarity-based bipartite soft
matching~\cite{bolya2023token}. Building on content-dependent selection,
PiToMe adds a token-energy criterion to protect distinctive
representations~\cite{3737916.3738885}. These methods use learned feature content to identify redundancy,
providing a starting point for incorporating measurement-grid and signal
context into WFM merging.

The structure relevant to merging depends on what the tokens represent.
In wireless semantic communication, token merging reduces the
communication and computation associated with source
representations~\cite{11454594, 11591026}. WFMs process wireless measurements themselves, so CSI and RF layouts
provide an additional basis for organizing merge groups according to
input coordinates.

Locality-aware methods provide a foundation for maintaining that spatial
or sequential relationship. G\"otz et al. constrain neighborhoods in
time-series transformers and state-space models to control complexity
and support causal processing~\cite{gotz2025local}. WiCoM extends locality-aware token merging through
hierarchical graph-structured representation
coarsening. Unlike learned graph encoders, it uses
sparse measurement graphs to guide feature
aggregation without additional training.
Building on graph contraction and weighted
aggregation~\cite{loukas2019graph,bolya2023token},
its disjoint matching uses a shared budget across
row paths while preserving contiguous original-patch
support. On these evolving graphs, CSI neighborhood
residuals guide edge selection, while RF signalness
guides selection, fusion, and propagation.
The resulting procedure combines structural
consistency with modality-aware representation
reduction within frozen WFMs.

\section{System Model}
\label{sec:system_model}

In this section we present our system model used for task evaluation. Table~\ref{tab:notation} summarizes the principal symbols used in the
model and coarsening procedure.
\begin{table*}[!t]
\caption{Table of main symbols and notation.}
\label{tab:notation}
\centering
\footnotesize
\setlength{\tabcolsep}{5pt}
\renewcommand{\arraystretch}{1.12}
\begin{tabularx}{\textwidth}{@{}>{\raggedright\arraybackslash}p{0.115\textwidth}>{\raggedright\arraybackslash}X>{\raggedright\arraybackslash}p{0.13\textwidth}>{\raggedright\arraybackslash}X@{}}
\toprule
Symbol & Meaning & Symbol & Meaning \\
\midrule
$\mathbf X$ & Input with $C$ channels and spatial size $H\times W$ &
$\mathcal S_i,\sigma_i$ & Original-patch support and size $\sigma_i=|\mathcal S_i|$ \\
$P_h,P_w$ & Patch height and width &
$\rho_i,\chi_i$ & Original row label and column centroid \\
$R,S,N$ & Initial rows $R$, columns $S$, and patch count $N=RS$ &
$\mu_e$ & Normalized-feature compatibility of edge $e$ \\
$B,b$ & Block count and index $b=0,\ldots,B-1$ &
$\delta_i,\ell_e$ & Laplacian residual and scaled edge penalty \\
$d,d_{\mathrm{ff}}$ & Token and FFN hidden dimensions &
$\eta$ & CSI residual-penalty coefficient \\
$H_{\mathrm{att}},d_h$ & Head count and dimension $d_h=d/H_{\mathrm{att}}$ &
$q_i$ & RF signalness proxy of token $i$ \\
$\mathbf z_i,\bar{\mathbf z}_i$ & Token feature and its normalized version &
$\lambda_{\mathrm{bg}},\lambda_{\mathrm{bd}}$ & RF reward and boundary-penalty coefficients \\
$\mathbf Z_b,\widetilde{\mathbf Z}_b$ & Sequences before and after block-$b$ coarsening &
$\alpha,\beta$ & Feature-norm exponent and RF fusion coefficient \\
$n_b,n_{b,r}$ & Patch-token counts overall and in row $r$ &
$\omega_i$ & Positive fusion weight of token $i$ \\
$\kappa_b,k_b$ & Requested and achieved block-$b$ contractions &
$s_e,u_e$ & Edge score and nonnegative matching utility \\
$L_b,N_{\mathrm{final}}$ & Post-merge/final lengths, including the class token &
$\xi_e$ & Binary edge-selection variable \\
$\mathcal G_b$ & Row-path graph $(\mathcal V_b,\mathcal E_b)$ &
$\mathcal M_b$ & Selected matching, with $k_b=|\mathcal M_b|$ \\
$\mathcal N_b(i)$ & Graph neighbors of token $i$ &
$\mathcal M_b^{\mathrm g},\mathcal M_b^\star$ & Greedy and optimal capped matchings \\
\bottomrule
\end{tabularx}
\end{table*}

\subsection{Task-adapted WFM Inference}
\label{subsec:system_wfm}

We consider a pretrained transformer-based WFM adapted to an image-like
wireless task. The model consists of an input tokenizer, a transformer encoder, and a prediction
head, following the WavesFM architecture
\cite{aboulfotouh20256g,aboulfotouh2026multimodalwirelessfoundationmodels}.
For a preprocessed input $\mathbf X\in\mathbb R^{C\times H\times W}$,
the inference pipeline is
\begin{equation}
 \widehat{\mathbf y}
 =h\!\left(f\!\left(\phi(\mathbf X)\right)\right),
 \label{eq:wfm_pipeline}
\end{equation}
where $\phi$ is the tokenizer, $f$ is the encoder, and $h$ is the task
head, which produces class logits or position coordinates. Tasks share
the encoder architecture and use task-specific adapted checkpoints,
with all parameters fixed during merging evaluation. We omit task
and modality indices for operations shared across inputs, while the
meanings of the $C$ channels and spatial axes follow the dataset and
preprocessing described in Section~\ref{subsec:datasets}.

\subsection{Patch Tokenization}
\label{subsec:system_tokenization}

Partitioning the input into nonoverlapping $P_h\times P_w$ patches
gives an initial grid with $R=H/P_h$ rows, $S=W/P_w$ columns, and
$N=RS$ patch tokens. For the patch $\mathbf X_{r,c}$ at row $r$ and
column $c$, its embedding is
\begin{equation}
 \mathbf z^0_{r,c}=g_{\mathrm{tok}}(\mathbf X_{r,c})+
 \mathbf e_{r,c},\qquad \mathbf z^0_{r,c}\in\mathbb R^d,
 \label{eq:patch_embedding}
\end{equation}
where $g_{\mathrm{tok}}$ includes the patch projection and any input-channel
adapter, and $\mathbf e_{r,c}$ is the positional embedding. The
construction follows ViT~\cite{dosovitskiy2021image}.

The tokenizer arranges patches in row-major order, adds the class token
at the start, and applies any checkpoint-specific conditioning to produce
$\mathbf Z_0\in\mathbb R^{(N+1)\times d}$. 
The class token summarizes the input for the task
head and continues to receive transformer updates,
although it is excluded from merge candidates.
The patch embeddings serve as node representations
on a sparse measurement graph, with grid coordinates
stored as nontrainable metadata to define adjacency
and guide graph-based coarsening in Section~IV.

\subsection{Transformer Encoder}
\label{subsec:system_encoder}

The encoder contains $B$ pre-normalized transformer blocks. For an input
$\mathbf Z_b$ to block $b$, let $\mathbf U_b=\operatorname{LN}_{b,1}(\mathbf Z_b)$.
With $H_{\mathrm{att}}$ heads and head dimension $d_h=d/H_{\mathrm{att}}$,
the query, key, and value matrices of head $a$ are
\begin{equation}
 \mathbf Q_{b,a}=\mathbf U_b\mathbf W^Q_{b,a},\quad
 \mathbf K_{b,a}=\mathbf U_b\mathbf W^K_{b,a},\quad
 \mathbf V_{b,a}=\mathbf U_b\mathbf W^V_{b,a},
 \label{eq:qkv}
\end{equation}
where each projection maps $d$ features to $d_h$ features, with bias
terms omitted for clarity. Applying row-wise softmax gives the head
output, and concatenating and projecting the heads gives the multi-head
output:
\begin{equation}
 \begin{split}
 \mathbf O_{b,a}&=\operatorname{softmax}\!\left(
 \frac{\mathbf Q_{b,a}\mathbf K_{b,a}^{\mathsf T}}{\sqrt{d_h}}
 \right)\mathbf V_{b,a},\\
 \operatorname{MSA}_b(\mathbf U_b)&=
 \operatorname{Concat}_{a=1}^{H_{\mathrm{att}}}(\mathbf O_{b,a})
 \mathbf W^O_b.
 \end{split}
 \label{eq:attention}
\end{equation}
The attention and FFN residual updates are
\begin{equation}
 \begin{split}
 \mathbf Y_b&=\mathbf Z_b+\operatorname{MSA}_b(\mathbf U_b),\\
 \mathbf Z_{b+1}&=\mathbf Y_b+
 \operatorname{FFN}_b\!\left(\operatorname{LN}_{b,2}(\mathbf Y_b)\right).
 \end{split}
 \label{eq:transformer_block}
\end{equation}
The FFN applies two token-wise linear maps with hidden dimension
$d_{\mathrm{ff}}$ and a nonlinear activation, following the standard
transformer block~\cite{vaswani2017attention}. After the final block,
output normalization produces the class-token feature used by the task
head. In the unmerged model, every block processes all $N+1$ tokens.

\subsection{Sequence-dependent Computation}
\label{subsec:system_complexity}

For a block processing $L$ tokens, the attention projections and FFN
require $\mathcal O(Ld^2+Ld\,d_{\mathrm{ff}})$ arithmetic work, while
the attention-score and weighted-value products require
$\mathcal O(L^2d)$~\cite{vaswani2017attention}. Token reduction therefore
saves both token-wise computation and the quadratic attention products.
The principal matrix-product count of one block is
\begin{equation}
 c_{\mathrm{enc}}(L)=4Ld^2+2L^2d+2Ld\,d_{\mathrm{ff}}.
 \label{eq:block_macs}
\end{equation}
The terms count the attention projections, attention-score and
weighted-value products, and FFN projections, respectively. We define
one MAC as a scalar multiplication accumulated into a sum and report
$10^9$ MACs as one GMAC.

An implementation that materializes every attention matrix uses
$\mathcal O(H_{\mathrm{att}}L^2)$ storage for those matrices, whereas
exact-attention implementations such as FlashAttention avoid storing
them in full~\cite{dao2022flashattention}. We report encoder GMACs
alongside complete-forward throughput to distinguish the matrix-product
count from measured implementation performance.

\section{Proposed Wireless-aware Coarsening and Merging}
\label{sec:method}

\begin{figure*}[t]
 \centering
 \begin{overpic}[width=0.92\textwidth]{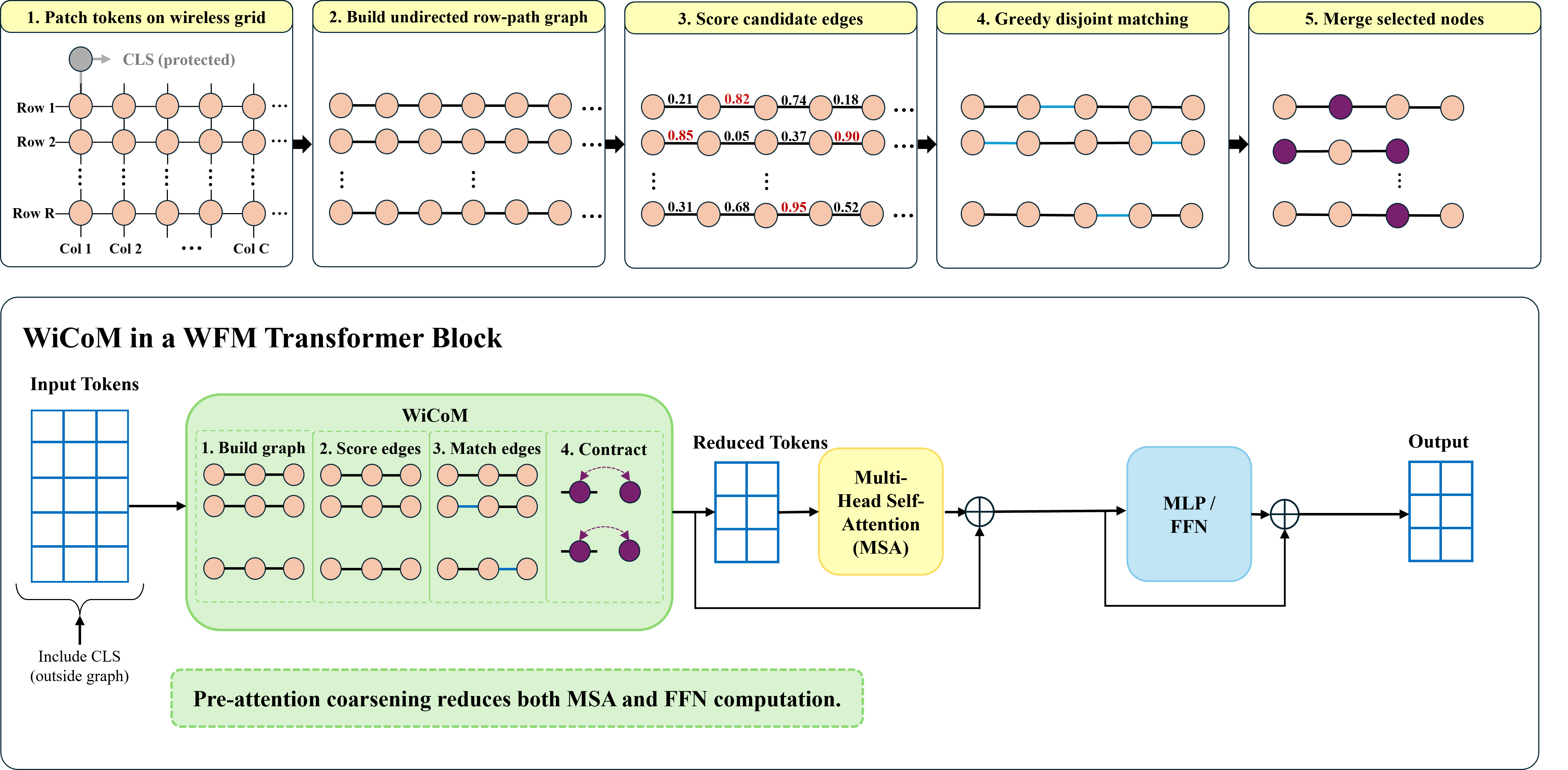}
 \put(14.7,33.1){\color{white}\rule{18pt}{8pt}}
 \put(15.1,33.55){\fontsize{4.25}{4.25}\selectfont\bfseries Col $S$}
 \end{overpic}
 \caption{WiCoM framework. Consecutive tokens in each original row form
 candidate edges, which modality-dependent scores rank for disjoint
 matching and contraction before both transformer sublayers. Rectangular
 token icons depict the reduced sequence, whose original rows may retain
 different numbers of tokens. The lower schematic omits layer normalizations.}
 \label{fig:wicom_framework}
\end{figure*}

WiCoM performs graph-structured representation
coarsening by treating wireless patch tokens as
vertices of a sparse measurement graph whose edges
specify permissible contractions. Modality-dependent
scores rank candidate edges, and budgeted matching
selects vertex-disjoint pairs to contract before
transformer processing. Building on graph coarsening
and weighted token aggregation~\cite{loukas2019graph,bolya2023token},
the framework combines persistent structural
constraints with CSI- and RF-specific merging
preferences.
Fig.~\ref{fig:wicom_framework} illustrates the full
procedure, and Algorithm~\ref{alg:wicom} summarizes one coarsening step.

\subsection{Token Metadata and Pre-attention Coarsening}
\label{subsec:pre_attention}

At the entrance to block $b\in\{0,\ldots,B-1\}$, let $n_b$ denote the
number of non-class tokens, so that
$\mathbf Z_b\in\mathbb R^{(n_b+1)\times d}$ and $n_0=N$. Each token $i$
carries its original row label $\rho_i$, column centroid $\chi_i$, and
support size $\sigma_i$, initialized as $(\rho_i,\chi_i,\sigma_i)=(r,c,1)$
for patch $(r,c)$. Its merge support $\mathcal S_i$ is the set of original
patches joined by contraction, with $\sigma_i=|\mathcal S_i|$. We suppress
the block index on local features, metadata, and edge scores below.

At a selected block, WiCoM operates before both sublayers:
\begin{equation}
 \widetilde{\mathbf Z}_b=\operatorname{WiCoM}(\mathbf Z_b;\kappa_b),
 \qquad
 \mathbf Z_{b+1}=\operatorname{Block}_b(\widetilde{\mathbf Z}_b),
 \label{eq:pre_attention_merge}
\end{equation}
where $\kappa_b$ is the requested number of contractions. If $k_b$ pairs
are selected, then
\begin{equation}
 L_b=n_b+1-k_b,\qquad n_{b+1}=n_b-k_b,\qquad 0\leq k_b\leq\kappa_b.
 \label{eq:token_recurrence}
\end{equation}
The coarsening step copies the class token unchanged and passes the
$L_b$ retained tokens to attention and the FFN. Updated metadata then
accompanies the resulting features into the next block.

\subsection{Row-path Candidate Graph}
\label{subsec:row_graph}

Let $\mathcal G_b=(\mathcal V_b,\mathcal E_b)$ be an undirected graph
with $\mathcal V_b=\{1,\ldots,n_b\}$, excluding the class token. Within
row $r$, order the $n_{b,r}$ current tokens by increasing column
centroid and denote them by $i_{r,1},\ldots,i_{r,n_{b,r}}$. Consecutive
tokens define the candidate edge set
\begin{equation}
 \mathcal E_b=\bigcup_{r=1}^{R}
 \bigl\{\{i_{r,t},i_{r,t+1}\}:t=1,\ldots,n_{b,r}-1\bigr\}.
 \label{eq:row_path_edges}
\end{equation}
The graph is a disjoint union of paths with at most two candidate
neighbors per token~\cite{diestel2025graph}. Original-grid metadata
determines the ordering, ensuring that contractions join adjacent
supports within the same row.

There are $n_b-R$ candidate edges, and every original row retains at
least one token. Repeated matching contractions preserve contiguous
original-column support, giving a minimum sequence length of $R+1$
including the class token. Appendix~\ref{app:row_path} proves these
properties. Each support records the original patches combined into a
token, whose features exchange information across rows through
self-attention. Table~\ref{tab:physical_axes} relates this construction
to the input layouts used in the evaluation.

\subsection{Modality-aware Edge Scoring}
\label{subsec:scoring}

For current token feature $\mathbf z_i$, define its normalized feature
and the compatibility of candidate edge $e=\{i,j\}$ as
\begin{equation}
 \overline{\mathbf z}_i=
 \frac{\mathbf z_i}{\max\{\|\mathbf z_i\|_2,\epsilon_z\}},
 \qquad
 \mu_e=\overline{\mathbf z}_i^{\mathsf T}\overline{\mathbf z}_j,
 \label{eq:cosine_compatibility}
\end{equation}
where $\epsilon_z>0$ prevents division by zero and $\mu_e$ equals
cosine similarity whenever the norm floor is inactive.

Scalar min--max scaling is applied separately to each input by
subtracting the smallest value in a collection and dividing by its
range plus a small positive constant. For edge penalties and utilities,
the collection contains the current candidate edges, while RF statistics
are scaled over the initial patches. Constant collections map to zero,
and an empty candidate set leaves the input unchanged.

\subsubsection{Laplacian-gated score for CSI inputs}
Let $\mathcal N_b(i)$ contain token $i$'s neighbors in the current path.
For a non-isolated token, define
\begin{equation}
 \delta_i=\left\|\overline{\mathbf z}_i-
 \frac{1}{|\mathcal N_b(i)|}\sum_{j\in\mathcal N_b(i)}
 \overline{\mathbf z}_j\right\|_2^2,
 \label{eq:lap_residual_local}
\end{equation}
and set $\delta_i=0$ for an isolated token. This squared local response
of the random-walk graph Laplacian measures how far a normalized
feature lies from the average of its graph
neighbors~\cite{vonluxburg2007tutorial,shuman2013emerging}.

For each edge $e=\{i,j\}$, we sum the endpoint residuals and min--max
scale the sums over the current candidate edges to obtain the penalty
$\ell_e$. The CSI score is then
\begin{equation}
 s_e^{\mathrm{CSI}}=\mu_e-\eta\ell_e,
 \label{eq:csi_score}
\end{equation}
where $\eta\geq0$ controls the strength of the residual penalty. Even
when two tokens have high cosine similarity, their pair receives lower
priority if both differ from the surrounding row. Tokens that also
agree with their neighbors retain a high score, and setting $\eta=0$
recovers cosine-only row-path scoring.

The Laplacian gate is a soft penalty on local latent-feature variation
on the current unweighted graph. Each neighbor contributes equally to
the residual, including after contraction when neighboring supports may
have unequal physical widths.

\subsubsection{Signal-aware score for RF inputs}
Sig-WiCoM derives a patch-level signalness proxy from a grayscale map
with values in $[0,1]$, aligned with the preprocessed RF input. For each
initial patch, we compute the mean and peak pixel intensity together
with local contrast. Contrast is the absolute difference between the
patch mean and the average of the means in its centered $3\times3$
patch neighborhood, including the patch itself. At image boundaries,
this average uses the valid neighboring patches.

The three statistics are min--max scaled independently over all initial
patches in the image, then combined with weights $0.50$ for mean
intensity, $0.30$ for peak intensity, and $0.20$ for contrast. A final
min--max scaling initializes the signalness $q_i$ of patch $i$. These
cues capture sustained intensity, localized bright responses, and
departures from the surrounding patches, respectively.

We compute the proxy once from the image and carry its updated values
through subsequent blocks using Section~\ref{subsec:contraction}. The
proxy $q_i$ measures relative visual intensity and contrast in the
rendered waterfall image.

For $e=\{i,j\}\in\mathcal E_b$, the RF edge-ranking score is
\begin{equation}
 \begin{split}
 s_e^{\mathrm{RF}}={}&\mu_e+
 \lambda_{\mathrm{bg}}\bigl(1-\max\{q_i,q_j\}\bigr)\\
 &-\lambda_{\mathrm{bd}}|q_i-q_j|,
 \end{split}
 \label{eq:rf_score}
\end{equation}
where $\lambda_{\mathrm{bg}},\lambda_{\mathrm{bd}}\geq0$ and larger
$s_e^{\mathrm{RF}}$ favors contraction. The first term measures latent
compatibility, the second rewards pairs whose endpoints both have low
signalness, and the third penalizes differences between the endpoints.
Using the maximum in the background reward limits that reward whenever
either token has high signalness.

For equal cosine compatibility, the idealized pair $(q_i,q_j)=(0,0)$
receives the reward $\lambda_{\mathrm{bg}}$, $(1,1)$ receives no
signalness adjustment, and $(0,1)$ incurs the penalty
$\lambda_{\mathrm{bd}}$. Signal-like pairs can therefore merge when
their features are sufficiently compatible, while pairs spanning a
signal--background transition receive lower priority.

\subsection{Proposed Budgeted Matching and Greedy Solution}
\label{subsec:matching}

Let $s_e$ be the CSI or RF score and $u_e$ its min--max-scaled value
across the current candidate edges. Scaling preserves the edge ordering
and provides nonnegative utilities for the matching objective. Because
feasible matchings may have different cardinalities, shifting scores
can change the optimum of their sum, so we define the objective
directly in terms of $u_e$.

Let $\xi_e\in\{0,1\}$ indicate whether edge $e$ is selected. The
cardinality-constrained weighted-matching problem is

\begin{subequations}\label{eq:matching_objective}
\begin{align}
 \underset{\{\xi_e\}}{\operatorname{maximize}}\quad
 &\sum_{e\in\mathcal E_b}u_e \xi_e
 \label{eq:matching_objective_value}\\
 \operatorname{subject\ to}\quad
 &\sum_{e\in\mathcal E_b:\,i\in e}\xi_e\leq1,
      &&i\in\mathcal V_b,
 \label{eq:matching_disjoint}\\
 &\sum_{e\in\mathcal E_b}\xi_e\leq\kappa_b,
 \label{eq:matching_cap}\\
 &\xi_e\in\{0,1\}, &&e\in\mathcal E_b.
 \label{eq:matching_binary}
\end{align}
\end{subequations}
Constraint~\eqref{eq:matching_disjoint} limits each token to one
contraction per block, while \eqref{eq:matching_cap} enforces the budget
and \eqref{eq:matching_binary} makes the choices discrete. Excluding the
class token from $\mathcal V_b$ protects it throughout selection.
Together, these constraints produce a matching whose contractions can
be applied simultaneously.

WiCoM approximates the objective with sorted greedy weighted
matching~\cite{drake2003matching}. It scans edges in nonincreasing
utility, accepts an edge when both endpoints are unused, and marks
those endpoints unavailable for further selection. The scan ends after
$\kappa_b$ acceptances or once all candidates have been considered,
producing the matching $\mathcal M_b$ with $k_b=|\mathcal M_b|$.
Since scores and utilities have the same ordering, the implementation
can sort $s_e$ directly without materializing $u_e$.

For nonnegative utilities, capped greedy matching achieves at least
half the optimal utility, as shown by the charging argument in
Appendix~\ref{app:matching}~\cite{drake2003matching}. The selected count
can still fall below the cap. For example, choosing the middle edge of
a four-token path blocks both outer edges, leaving one contraction
even when the cap is two. Equation~\eqref{eq:token_recurrence} therefore
uses the achieved count $k_b$. When all scores are equal, the normalized
objective is zero and tie-breaking determines the selected pairs.

\subsection{Weighted Edge Contraction and Metadata Updates}
\label{subsec:contraction}

For token $i$, define the positive fusion weight
\begin{equation}
 \omega_i=\sigma_i(\|\mathbf z_i\|_2+\epsilon_{\omega})^{\alpha}
 \begin{cases}
 1, & \text{CSI inputs},\\
 1+\beta q_i, & \text{RF inputs},
 \end{cases}
 \label{eq:fusion_weight}
\end{equation}
where $\epsilon_{\omega}>0$ and $\alpha,\beta\geq0$. The support-size
factor accounts for unequal numbers of ancestral patches, following
size-aware token averaging~\cite{bolya2023token}, while the feature-norm
factor adjusts the endpoints' relative contributions. For RF inputs,
$1+\beta q_i$ further increases the weight of a high-signalness token.

Each selected edge $e=\{i,j\}\in\mathcal M_b$ is replaced by
\begin{equation}
 \widetilde{\mathbf z}_e=
 \frac{\omega_i\mathbf z_i+\omega_j\mathbf z_j}{\omega_i+\omega_j}.
 \label{eq:contracted_feature}
\end{equation}
This convex combination places the merged feature closer to the
endpoint with the larger weight. Selection compares feature directions
through cosine similarity, while contraction combines the unnormalized
features. Setting $\alpha=\beta=0$ recovers support-size-weighted
averaging.

The new token has support $\widetilde{\mathcal S}_e=\mathcal S_i\cup\mathcal S_j$
and size $\sigma_i+\sigma_j$. It retains the common row label and
receives the column centroid
\begin{equation}
 \widetilde\chi_e=\frac{\sigma_i\chi_i+\sigma_j\chi_j}{\sigma_i+\sigma_j}.
 \label{eq:metadata_update}
\end{equation}
Weighting by support size keeps $\widetilde\chi_e$ equal to the centroid
of the original patch columns, independently of the feature weights.
For RF inputs, we also propagate signalness as
\begin{equation}
 \widetilde q_e=\max\{q_i,q_j\}.
 \label{eq:signalness_update}
\end{equation}
Repeated application of~\eqref{eq:signalness_update} preserves the
strongest initial signalness cue within each merged support through
successive contractions. Unselected features and metadata remain
unchanged, and the reduced tokens are ordered by row and centroid
before the class token is prepended.

\subsection{Computational Complexity Analysis}
\label{subsec:method_complexity}

With $\mathcal O(n_b)$ edges in the row-path graph, feature
normalization, local residuals, edge scoring, and contraction require
$\mathcal O(n_bd)$ arithmetic work. Candidate sorting requires
$\mathcal O(n_b\log n_b)$ comparisons~\cite{cormen2022algorithms}, followed
by a linear greedy scan. Grouping or sorting the tokens by metadata
fits within the same bound, giving total work per selected block of
\begin{equation}
 \mathcal O(n_bd+n_b\log n_b).
 \label{eq:merge_overhead}
\end{equation}
RF signalness extraction adds a one-time $\mathcal O(HW)$ pass over the
image. All similarity computations use the sparse candidate set, avoiding
a dense all-pairs matrix. The work bound includes comparisons and
elementwise operations in the merging step, which are excluded from
the encoder's dense matrix-product count.

After contraction, the encoder processes the shorter sequence
in~\eqref{eq:token_recurrence}, while the full forward pass also includes
tokenization, the head, and merge overhead. If samples retain different
numbers of tokens, dense batched execution follows the padded sequence
length. Complete-forward measurements capture these implementation
costs alongside the analytical encoder savings.

\begin{algorithm}[t]
 \caption{WiCoM coarsening before block $b$}
 \label{alg:wicom}
 \begin{algorithmic}[1]
 \Require $\mathbf Z_b$, metadata $(\rho_i,\chi_i,\sigma_i)$, cap
 $\kappa_b$, mode; current $q_i$ for RF inputs
 \Ensure $\widetilde{\mathbf Z}_b$, updated metadata, achieved count $k_b$
 \State Exclude the class token and order tokens within each row.
 \State Construct $\mathcal E_b$ using~\eqref{eq:row_path_edges}.
 \If{$\mathcal E_b=\varnothing$ or $\kappa_b=0$}
  \State \Return the input, unchanged metadata, and $k_b=0$.
 \EndIf
 \State Compute $\mu_e$ for all candidates using~\eqref{eq:cosine_compatibility}.
 \If{mode is CSI}
  \State Compute $\delta_i$ and $s_e^{\mathrm{CSI}}$ by
  \eqref{eq:lap_residual_local}--\eqref{eq:csi_score}.
 \Else
  \State Compute $s_e^{\mathrm{RF}}$ using~\eqref{eq:rf_score}.
 \EndIf
 \State Sort candidate edges by nonincreasing $s_e$.
 \State Initialize $\mathcal M_b=\varnothing$ and mark all vertices unused.
 \For{each edge $e=\{i,j\}$ in the sorted order}
  \If{$|\mathcal M_b|=\kappa_b$}
   \State \textbf{break}
  \EndIf
  \If{both $i$ and $j$ are unused}
   \State Add $e$ to $\mathcal M_b$ and mark $i,j$ used.
  \EndIf
 \EndFor
 \State Contract selected edges using~\eqref{eq:fusion_weight}--\eqref{eq:contracted_feature}.
 \State Add support sizes, retain the common row, and update the
 centroid by~\eqref{eq:metadata_update}; for RF, use~\eqref{eq:signalness_update}.
 \State Retain unselected tokens, order by row and centroid, and
 prepend the class token.
 \State \Return the reduced sequence, metadata, and $k_b=|\mathcal M_b|$.
 \end{algorithmic}
\end{algorithm}

\section{Experimental Setup}
\label{sec:experimental_setup}

\subsection{Backbone, Task Adaptation, and Inference Setting}
\label{subsec:exp_backbone}

All tasks use the image-input branch of
WavesFM~\cite{aboulfotouh20256g,aboulfotouh2026multimodalwirelessfoundationmodels,wavesfmcode}
with the \texttt{vit\_multi\_small} configuration, comprising embedding
dimension $d=256$, $B=8$ blocks, $H_{\mathrm{att}}=8$ heads, and FFN
dimension $d_{\mathrm{ff}}=1024$. We retain WavesFM's preprocessing and
task-adaptation procedure and apply our modifications at inference time.
Its FT2 configuration freezes the first six blocks and adapts the final
two together with the tokenizer, any channel adapter, class token,
final normalization, task head, and enabled modality-conditioning
parameters~\cite{wavesfmcode}.

For each task, model adaptation uses the training partition and
predictive metrics are computed on a disjoint held-out test set. Ten
independently seeded FT2 runs share the same pretrained initialization
and adaptation configuration. Within each run, the full WFM, ToMe,
PiToMe, WiCoM, and the CSI and RF ablations use the same adapted checkpoint and
test subset at every budget. This pairing holds task adaptation and
evaluation samples constant when comparing inference methods.

Adaptation follows WavesFM's AdamW optimizer and cosine learning-rate
schedule with warmup~\cite{wavesfmcode}, using the task-specific losses
described below. All tokenizer, conditioning, encoder, and head
parameters are then frozen for test evaluation, with no method-specific
fine-tuning. The reported dispersion covers the complete seeded
adaptation-and-evaluation procedure.

Each input is resized to $224\times224$ and divided into $16\times16$
patches, producing 196 patch tokens and one protected class token.
This common image-input setting allows us to compare token coarsening
across tasks within the inherited WFM pipeline. Raw-IQ inference is
left for future work.

\subsection{Datasets and Tasks}
\label{subsec:datasets}

The evaluation covers CSI-based positioning (POS), human activity
sensing (HAS), and RF waterfall-image classification (RFS), with input
layouts summarized in Table~\ref{tab:physical_axes}. The axis descriptions
follow the preprocessed grids, whose sampling resolution changes under
interpolation. Row-path contractions preserve the ancestry of patches
on these grids.

\begin{table*}[t]
 \caption{Preprocessed input layouts and row-path merge interpretation.}
 \label{tab:physical_axes}
 \centering
 \footnotesize
 \setlength{\tabcolsep}{4pt}
 \renewcommand{\arraystretch}{1.17}
 \begin{tabularx}{\textwidth}{@{}l*{4}{>{\raggedright\arraybackslash}X}@{}}
 \toprule
 Task & Input channels & Vertical coordinate & Horizontal coordinate &
 Interpretation of a row-path contraction \\
 \midrule
 POS & Four base-station-associated CFR feature maps;
 cached shape $4\times224\times224$ &
 Row coordinate of the synthesized MIMO-CFR feature map &
 Column coordinate of the synthesized MIMO-CFR feature map &
 Combines horizontally adjacent regions of the synthesized channel fingerprint while preserving their original row membership. \\
 HAS & Three receive-antenna CSI-amplitude channels;
 cached shape $3\times224\times224$ &
 Subcarrier coordinate, originating from 114 subcarrier entries &
 Temporal coordinate, resampled to 224 pixels &
 Combines adjacent temporal patch regions within a fixed
 subcarrier-related token row. \\
 RFS & One grayscale waterfall channel;
 cached shape $1\times224\times224$ &
 Frequency-related image coordinate after the $90^\circ$ rotation &
 Time-related image coordinate after the $90^\circ$ rotation &
 Combines adjacent temporal image regions within a fixed
 frequency-related token row. \\
 \bottomrule
 \end{tabularx}
\end{table*}

\subsubsection{5G NR positioning}
POS uses the outdoor scene of the 5G New Radio (NR) CSI positioning
dataset~\cite{jsat-pb50-21}, introduced by Gao et al.~\cite{gao2022positioning}.
Each observation contains channel-frequency-response (CFR) fingerprints
associated with four base stations and is labeled by the user
equipment's three-dimensional position~\cite{aboulfotouh20256g}. The
dataset-generation procedure assembles MIMO channel features into an
image representation~\cite{gao2022positioning}, so its spatial indices
refer to channel-fingerprint coordinates.

We preserve the released feature packing and WavesFM's floating-point
conversion, bicubic resizing to $224\times224$, and outdoor-scene
normalization and standardization~\cite{wavesfmcode}. The resulting
$4\times224\times224$ input keeps the stored order of the two spatial
dimensions, which Table~\ref{tab:physical_axes} describes using feature-grid
coordinates. Each patch spans all four input channels, so a row-path
contraction combines neighboring fingerprint regions across the
base-station-associated maps.

A three-output linear head predicts normalized position coordinates
and is adapted using mean-squared error. Evaluation converts the
predictions and targets back to meters before averaging their Euclidean
distance.

\subsubsection{Human activity sensing}
HAS uses the EfficientFi WiFi CSI sensing benchmark~\cite{9667414}, with
each observation represented by a $(3,114,T)$ CSI-amplitude tensor.
The dimensions correspond to three receive antennas, 114 subcarrier
entries, and $T$ temporal samples. WavesFM reshapes the loaded
amplitudes into this channel--subcarrier--time order before bicubic
resizing, normalization, and standardization, following the sensing
representation in~\cite{9667414,yang2023sensefi}. The cached input has
shape $3\times224\times224$, with a resampled temporal coordinate along
the horizontal axis.

The six activity classes are running, walking, falling, boxing, arm
circling, and floor cleaning. A six-output linear head predicts the
class, and we report mean per-class accuracy (PCA). Row-path merging
in this layout combines adjacent temporal regions within each original
subcarrier-related token row.

\subsubsection{RF waterfall-image classification}
RFS uses the 20 named classes from the Radio Frequency Signal Image
Classification dataset~\cite{halcy0nic_rf_signals,halcyonic2024description},
excluding the release's \texttt{Unknown} category. Preprocessing rotates
each image $90^\circ$ counterclockwise, converts it to grayscale,
bicubically resizes it to $224\times224$, and normalizes the resulting
single-channel input. The rotation places the frequency-related
coordinate vertically and the time-related coordinate horizontally,
up to an axis reversal. Pixel intensities retain the characteristics
of the original waterfall display and colormap.

A 20-output linear head predicts the signal class using a stratified
80/20 train--test split, with performance measured by PCA. Sig-WiCoM
merges along the horizontal image direction, favoring low-signalness
pairs and penalizing signalness differences through~\eqref{eq:rf_score}.

\subsection{Compared Methods}
\label{subsec:compared_methods}

Full WFM (FT2) retains all 197 tokens throughout the encoder, providing
the reference for task performance and runtime. ToMe uses latent
similarity for bipartite soft matching without a row-path
constraint~\cite{bolya2023token}, while PiToMe adds a token-energy
criterion to protect distinctive representations~\cite{3737916.3738885}.

WiCoM-Lap combines the row-path graph with~\eqref{eq:csi_score} for POS
and HAS. For RFS, Sig-WiCoM uses~\eqref{eq:rf_score} together with
signal-aware fusion and maximum signalness propagation.
Table~\ref{tab:hyperparameters} lists the score coefficients, fusion
settings, and numerical safeguards. The coefficients were selected on a validation subset of the training data, without access to the held-out test set, and were then fixed across all ten runs and five merge budgets. We
compare these configurations without conducting an equal-budget
hyperparameter search for each method. The exponent
$\alpha=\WiCoMAlpha$ gives linear feature-norm weighting
in~\eqref{eq:fusion_weight}, and the size-weighted ablations set
$\alpha=0$.

\begin{table}[t]
\caption{WiCoM settings used in the evaluation.}
\label{tab:hyperparameters}
\centering
\footnotesize
\setlength{\tabcolsep}{4pt}
\renewcommand{\arraystretch}{1.10}
\begin{tabularx}{\columnwidth}{@{}Xr@{}}
\toprule
Hyperparameter & Value \\
\midrule
Feature-norm exponent $\alpha$ & $\WiCoMAlpha$  \\
CSI Laplacian penalty $\eta$ & $0.1$ \\
RF background reward $\lambda_{\mathrm{bg}}$ & $0.05$ \\
RF boundary penalty $\lambda_{\mathrm{bd}}$ & $0.25$ \\
RF fusion coefficient $\beta$ & $0.50$ \\
RF mean / peak / contrast weights & $0.50/0.30/0.20$ \\
RF contrast neighborhood & $3\times3$ \\
RF signalness propagation & Maximum \\
Norm and min--max safeguards & $\WiCoMEpsilon$ \\
Requested contractions per block $\kappa$ & $\{4,8,12,16,20\}$ \\
\bottomrule
\end{tabularx}
\end{table}

WiCoM contracts disjoint pairs before attention, whereas standard ToMe
merges after the attention residual and before the
FFN~\cite{bolya2023token}. ToMe's bipartite matching can also combine
several source tokens with one destination. Our main comparison
therefore includes each method's placement and aggregation choices,
while the CSI and RF ablations keep WiCoM's insertion point fixed to
examine individual components.

\subsection{Merge Budgets}
\label{subsec:exp_budgets}

Merging is applied to all eight blocks using requested per-block
budgets $\kappa\in\{4,8,12,16,20\}$. Each configuration uses a constant
schedule, $\kappa_b=\kappa$, with the achieved count $k_b$ determining
the final sequence length:
\begin{equation}
 N_{\mathrm{final}}=197-\sum_{b=0}^{7}k_b.
 \label{eq:actual_final_tokens}
\end{equation}
Every evaluated input attained the requested budget at every block
across all ten runs, giving $k_b=\kappa_b=\kappa$. The final sequence
lengths, including the class token, are therefore 165, 133, 101, 69,
and 37 for the five budgets. These achieved counts, reported in the
main tables, allow comparisons at matched final token counts.
Per-block computation still differs because each method merges at its
specified insertion point.

\subsection{Evaluation Metrics and Runtime Measurement}
\label{subsec:exp_metrics}

POS performance is measured by the arithmetic mean of the
three-dimensional Euclidean distance between predicted and ground-truth
positions, in meters. For HAS and RFS, PCA averages the fraction of
correctly classified samples equally across classes and is expressed
as a percentage. Lower POS error and higher PCA indicate better
performance, with PCA differences reported in percentage points.

The result tables report the arithmetic mean $\pm$ standard deviation
(SD) across the ten independent FT2 runs in
Section~\ref{subsec:exp_backbone}. Each run contributes one test-set
score: mean localization error for POS or class-averaged accuracy for
HAS and RFS. The SD summarizes run-to-run variability under fixed
merging coefficients and is expressed in meters for POS and percentage
points for PCA. Comparisons are paired within each run.

Bold entries identify the best mean task score and highest throughput
within each budget, with the full WFM serving as the unmerged reference.
The ablation tables highlight the best mean for each task.

The main tables report analytical encoder GMACs alongside
complete-forward throughput in images per second. For WiCoM, we sum
\eqref{eq:block_macs} using the reduced length at each block. For ToMe
and PiToMe, attention uses the incoming length and the FFN uses the
post-merge length~\cite{bolya2023token,3737916.3738885}. These counts cover
the encoder's dense matrix products, excluding tokenization, the head,
merge scoring and selection, and smaller elementwise operations. ToMe
and PiToMe consequently have identical encoder counts at a given
budget, although their merge overheads can differ. Measured throughput
captures the cost of the complete implementations.

\subsection{Implementation Details}
\label{subsec:exp_implementation}

We implement all methods in PyTorch using WavesFM's released image-input
pipeline~\cite{wavesfmcode}, retaining its preprocessing, model builder,
and task-metric routines. The token-merging implementations are adapted
to this transformer interface and applied to existing task-adapted
checkpoints using the configurations in
Section~\ref{subsec:compared_methods}. Graph construction, per-input
scores, and matching depend only on the input features and metadata.
Task labels enter the evaluation routine solely to compute prediction
metrics.

Runtime measurements use one NVIDIA GeForce RTX 4070 GPU and batch
size 128, with 30 warmup iterations followed by 120 timed forward
passes. The timed region covers the complete patched model, including
score computation, edge selection, contraction, and metadata updates.
Throughput is reported as a point estimate for this batched-GPU
execution setting.

\section{Experimental Evaluation}
\label{sec:experimental_evaluation}

\begin{table*}[t]
\centering
\caption{POS test-set results: mean $\pm$ SD over 10 independent FT2 runs.}
\label{tab:pos_main_results}
\small
\setlength{\tabcolsep}{8pt}
\renewcommand{\arraystretch}{1.10}
\begin{tabular}{lrrrrr}
\toprule
Method & $\kappa$ & Tokens & Mean error (m) $\downarrow$ & GMACs $\downarrow$ & Throughput (images/s) $\uparrow$ \\
\midrule
Full WFM & 0 & 197 & \ResultWithSD{1.288}{pos.full.0} & 1.398 & 1791.4 \\
\midrule
ToMe & 4 & 165 & \ResultWithSD{1.494}{pos.tome.4} & 1.272 & 1862.4 \\
PiToMe & 4 & 165 & \ResultWithSD{1.430}{pos.pitome.4} & 1.272 & 1857.3 \\
\textbf{WiCoM-Lap} & 4 & 165 & \textbf{\boldmath\ResultWithSD{1.343}{pos.wicom.4}} & 1.258 & \textbf{1882.4} \\
\midrule
ToMe & 8 & 133 & \ResultWithSD{1.724}{pos.tome.8} & 1.148 & 2060.1 \\
PiToMe & 8 & 133 & \ResultWithSD{1.650}{pos.pitome.8} & 1.148 & 2011.5 \\
\textbf{WiCoM-Lap} & 8 & 133 & \textbf{\boldmath\ResultWithSD{1.549}{pos.wicom.8}} & 1.120 & \textbf{2132.1} \\
\midrule
ToMe & 12 & 101 & \ResultWithSD{2.048}{pos.tome.12} & 1.026 & 2319.0 \\
PiToMe & 12 & 101 & \ResultWithSD{2.000}{pos.pitome.12} & 1.026 & 2267.3 \\
\textbf{WiCoM-Lap} & 12 & 101 & \textbf{\boldmath\ResultWithSD{1.872}{pos.wicom.12}} & 0.987 & \textbf{2398.4} \\
\midrule
ToMe & 16 & 69 & \ResultWithSD{2.538}{pos.tome.16} & 0.907 & 2557.0 \\
PiToMe & 16 & 69 & \ResultWithSD{2.400}{pos.pitome.16} & 0.907 & 2421.3 \\
\textbf{WiCoM-Lap} & 16 & 69 & \textbf{\boldmath\ResultWithSD{2.147}{pos.wicom.16}} & 0.856 & \textbf{2688.2} \\
\midrule
ToMe & 20 & 37 & \ResultWithSD{3.267}{pos.tome.20} & 0.790 & 2872.1 \\
PiToMe & 20 & 37 & \ResultWithSD{3.100}{pos.pitome.20} & 0.790 & 2701.3 \\
\textbf{WiCoM-Lap} & 20 & 37 & \textbf{\boldmath\ResultWithSD{2.975}{pos.wicom.20}} & 0.729 & \textbf{3012.3} \\
\bottomrule
\end{tabular}
\end{table*}

\begin{table*}[t]
\centering
\caption{HAS and RFS test-set results: mean $\pm$ SD over 10 independent FT2 runs. Proposed: WiCoM-Lap (HAS) and Sig-WiCoM (RFS).}
\label{tab:classification_main_results}
\small
\setlength{\tabcolsep}{5pt}
\renewcommand{\arraystretch}{1.12}
\begin{tabular}{lrrrrrrr}
\toprule
& & & & \multicolumn{2}{c}{HAS} & \multicolumn{2}{c}{RFS} \\
\cmidrule(lr){5-6}\cmidrule(lr){7-8}
Method & $\kappa$ & Tokens & GMACs $\downarrow$ & PCA (\%) $\uparrow$ & \shortstack{Throughput\\(images/s) $\uparrow$} & PCA (\%) $\uparrow$ & \shortstack{Throughput\\(images/s) $\uparrow$} \\
\midrule
Full WFM & 0 & 197 & 1.398 & \ResultWithSD{99.187}{has.full.0} & 1781.1 & \ResultWithSD{83.727}{rfs.full.0} & 1786.4 \\
\midrule
ToMe & 4 & 165 & 1.272 & \ResultWithSD{98.770}{has.tome.4} & 1861.4 & \ResultWithSD{80.536}{rfs.tome.4} & 1862.2 \\
PiToMe & 4 & 165 & 1.272 & \ResultWithSD{98.770}{has.pitome.4} & 1855.3 & \ResultWithSD{80.800}{rfs.pitome.4} & 1856.4 \\
\textbf{Proposed} & 4 & 165 & 1.258 & \textbf{\boldmath\ResultWithSD{98.970}{has.wicom.4}} & \textbf{1880.4} & \textbf{\boldmath\ResultWithSD{82.956}{rfs.wicom.4}} & \textbf{1881.5} \\
\midrule
ToMe & 8 & 133 & 1.148 & \ResultWithSD{98.770}{has.tome.8} & 2060.5 & \ResultWithSD{78.681}{rfs.tome.8} & 2060.9 \\
PiToMe & 8 & 133 & 1.148 & \ResultWithSD{98.770}{has.pitome.8} & 2012.5 & \ResultWithSD{78.900}{rfs.pitome.8} & 2010.9 \\
\textbf{Proposed} & 8 & 133 & 1.120 & \textbf{\boldmath\ResultWithSD{98.957}{has.wicom.8}} & \textbf{2133.1} & \textbf{\boldmath\ResultWithSD{81.663}{rfs.wicom.8}} & \textbf{2133.3} \\
\midrule
ToMe & 12 & 101 & 1.026 & \ResultWithSD{97.540}{has.tome.12} & 2323.0 & \ResultWithSD{74.030}{rfs.tome.12} & 2321.0 \\
PiToMe & 12 & 101 & 1.026 & \ResultWithSD{97.780}{has.pitome.12} & 2264.3 & \ResultWithSD{75.650}{rfs.pitome.12} & 2267.5 \\
\textbf{Proposed} & 12 & 101 & 0.987 & \textbf{\boldmath\ResultWithSD{98.790}{has.wicom.12}} & \textbf{2399.2} & \textbf{\boldmath\ResultWithSD{79.242}{rfs.wicom.12}} & \textbf{2398.6} \\
\midrule
ToMe & 16 & 69 & 0.907 & \ResultWithSD{97.123}{has.tome.16} & 2555.1 & \ResultWithSD{72.737}{rfs.tome.16} & 2557.2 \\
PiToMe & 16 & 69 & 0.907 & \ResultWithSD{97.335}{has.pitome.16} & 2424.3 & \ResultWithSD{73.200}{rfs.pitome.16} & 2420.3 \\
\textbf{Proposed} & 16 & 69 & 0.856 & \textbf{\boldmath\ResultWithSD{97.990}{has.wicom.16}} & \textbf{2689.2} & \textbf{\boldmath\ResultWithSD{75.455}{rfs.wicom.16}} & \textbf{2689.2} \\
\midrule
ToMe & 20 & 37 & 0.790 & \ResultWithSD{95.478}{has.tome.20} & 2874.1 & \ResultWithSD{61.215}{rfs.tome.20} & 2871.1 \\
PiToMe & 20 & 37 & 0.790 & \ResultWithSD{96.200}{has.pitome.20} & 2701.9 & \ResultWithSD{63.800}{rfs.pitome.20} & 2702.3 \\
\textbf{Proposed} & 20 & 37 & 0.729 & \textbf{\boldmath\ResultWithSD{97.200}{has.wicom.20}} & \textbf{3012.8} & \textbf{\boldmath\ResultWithSD{66.061}{rfs.wicom.20}} & \textbf{3013.3} \\
\bottomrule
\end{tabular}
\end{table*}

We first examine the task-performance--throughput tradeoff and the
effect of increasing the merge budget, then use CSI and RF ablations
and visualizations to explore the merging behavior.
Tables~\ref{tab:pos_main_results} and~\ref{tab:classification_main_results}
report held-out test performance for the full WFM, ToMe, PiToMe, and
the proposed variants, together with encoder GMACs and throughput. WiCoM reduces the encoder count from $1.398$~GMACs without
merging to $0.987$~GMACs at $\kappa=12$ and $0.729$~GMACs at
$\kappa=20$. For the post-attention ToMe and PiToMe configurations,
the corresponding counts are $1.026$ and $0.790$~GMACs. Complete-forward
throughput additionally captures the merging work excluded from these
matrix-product counts.

\subsection{Task-performance--Throughput Tradeoff}
\label{subsec:eval_throughput}

\begin{figure*}[t]
 \centering
 \subfloat[POS: lower error is better.]{\includegraphics[width=0.32\textwidth]{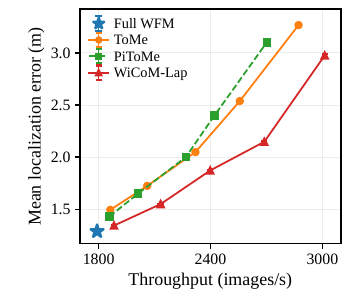}}
 \hfill
 \subfloat[HAS: higher PCA is better.]{\includegraphics[width=0.32\textwidth]{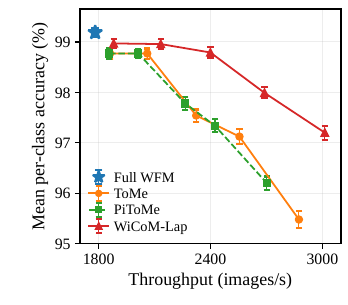}}
 \hfill
 \subfloat[RFS: higher PCA is better.]{\includegraphics[width=0.32\textwidth]{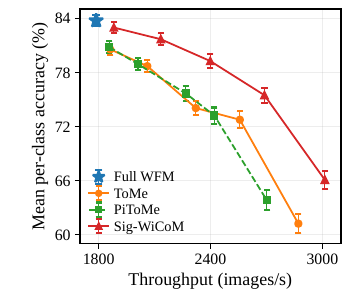}}
 \caption{Test-set task performance versus GPU throughput at batch size 128.
 Vertical bars show SD across ten runs.
 Each method's curve follows $\kappa=4,8,12,16,20$ from left to right.}
 \label{fig:performance_vs_throughput}
\end{figure*}

Fig.~\ref{fig:performance_vs_throughput} shows that WiCoM-Lap achieves
lower POS error and higher HAS accuracy than ToMe and PiToMe at every
nonzero budget, while Sig-WiCoM achieves higher RFS accuracy. Both
variants also deliver higher throughput at the corresponding budgets,
providing a better tradeoff between predictive performance and
inference speed for the compared configurations.

At $\kappa=12$, the proposed variants deliver approximately
$1.34$--$1.35\times$ the throughput of the full task models, with an
encoder cost of $0.987$ GMACs, approximately 29.5\% below the unmerged
count. Their POS error and HAS/RFS PCA also improve over both
compressed baselines, as detailed in the task-specific results below. The gain in speed comes with task-dependent changes relative to the
full models. At this budget, POS error rises from $1.288$ to
$1.872$~m, while HAS and RFS PCA decrease by $0.397$ and $4.485$
percentage points, respectively. Choosing a budget therefore involves
balancing throughput against the predictive accuracy needed by the
application.

\subsection{Effect of the Merge Budget}
\label{subsec:eval_budgets}

Tables~\ref{tab:pos_main_results}--\ref{tab:classification_main_results}
show how performance changes as the number of contractions per block
increases. Since every method attained its requested budgets, each
operating point compares matched final token counts. Larger budgets
generally increase POS error and reduce HAS and RFS accuracy, while
the proposed variants retain their advantage over the baselines
throughout the range. The tasks differ in their sensitivity to compression. HAS remains
close to the full-model accuracy ceiling at mild budgets, whereas POS
and RFS experience larger losses. At $\kappa=20$, WiCoM-Lap retains
$97.200\%$ HAS PCA and Sig-WiCoM retains $66.061\%$ RFS PCA, against
full-model values of $99.187\%$ and $83.727\%$. The same final token
count can therefore represent quite different predictive tradeoffs
across tasks.

\subsection{POS Localization Results}
\label{subsec:eval_pos}

WiCoM-Lap gives the lowest mean error among the compressed POS
configurations in Table~\ref{tab:pos_main_results}. At $\kappa=12$, it
achieves $1.872$~m, compared with
$2.048$~m for ToMe and
$2.000$~m for PiToMe. The respective
mean errors at $\kappa=16$ are
$2.147$, $2.538$, and $2.400$~m. Its advantage continues at
$\kappa=20$, where the error reaches
$2.975$~m against the
$1.288$~m unmerged reference. For accuracy-sensitive localization, $\kappa=4$ offers a milder
operating point, reducing computation from $1.398$ to $1.258$ GMACs
for a $0.055$~m increase in mean error, from $1.288$ to $1.343$~m.
At $\kappa=12$, the error is 8.6\% lower than ToMe's and 6.4\% lower
than PiToMe's, with a $0.584$~m increase over the full model. These
operating points allow different balances of inference cost and
localization accuracy.

WiCoM-Lap's throughput rises from $1882.4$ images/s at $\kappa=4$ to
$3012.3$ images/s at $\kappa=20$. At $\kappa=12$, it processes
$2398.4$ images/s, compared with $2319.0$ for ToMe and $2267.3$ for
PiToMe. This represents a $1.34\times$ increase over the full WFM and
a $3.4\%$ increase over ToMe, with the full-model speedup reaching
$1.68\times$ at $\kappa=20$. Across the five budgets, the equal-weight
average reductions in mean POS error are $0.237$~m relative to ToMe
and $0.139$~m relative to PiToMe, with a positive improvement at every
budget. The results thus show gains in both error and throughput
relative to the compressed baselines.

\subsection{HAS Sensing Results}
\label{subsec:eval_has}

The full HAS model achieves $99.187\%$
PCA, while WiCoM-Lap retains $98.970\%$ at $\kappa=4$ and
$98.790\%$ at $\kappa=12$. These values
correspond to losses of $0.217$ and $0.397$ percentage points from the
unmerged model. At $\kappa=12$, ToMe and PiToMe achieve
$97.540\%$ and
$97.780\%$, respectively. With stronger
compression at $\kappa=20$, WiCoM-Lap retains $97.200\%$ PCA,
exceeding ToMe by $1.722$ percentage points and PiToMe by $1.000$ point.

Throughput increases from $1781.1$ images/s for the full HAS model to
$2399.2$ images/s at $\kappa=12$ and $3012.8$ images/s at $\kappa=20$.
Among the three tasks, HAS offers the clearest operating range in which
coarsening produces a substantial throughput gain with a small absolute
accuracy loss. The accuracy advantage over the compressed baselines
becomes more pronounced at stronger compression
(Table~\ref{tab:classification_main_results}).

\subsection{RF Waterfall-image Classification Results}
\label{subsec:eval_rfs}

Sig-WiCoM achieves higher RFS PCA than ToMe and PiToMe at every nonzero
budget in Table~\ref{tab:classification_main_results}. At $\kappa=4$,
it retains $82.956\%$ PCA from the full model's $83.727\%$, and at
$\kappa=8$ it reaches $81.663\%$, compared with $78.681\%$ for ToMe
and $78.900\%$ for PiToMe. At $\kappa=12$, its
$79.242\%$ PCA exceeds
$74.030\%$ for ToMe and
$75.650\%$ for PiToMe. The
$5.212$-percentage-point gain over ToMe accompanies a throughput
increase from $2321.0$ to $2398.6$ images/s. At $\kappa=20$, Sig-WiCoM reaches $3013.3$ images/s and
$66.061\%$ PCA, while ToMe and PiToMe achieve $61.215\%$ and
$63.800\%$, respectively.

The RF configuration combines latent compatibility with image-derived
signalness to prioritize background-like pairs and discourage merging
across signalness transitions. Fusion and propagation carry this proxy
through successive contractions. The component studies in
Sections~\ref{subsec:ablation} and~\ref{subsec:rf_ablation} examine
the contributions of scoring and fusion for CSI and RF inputs,
respectively.

\begin{table}[!t]
\caption{CSI test-set ablation at $\kappa=12$: mean $\pm$ SD over 10 independent FT2 runs.}
\label{tab:csi_ablation}
\centering
\footnotesize
\setlength{\tabcolsep}{3pt}
\renewcommand{\arraystretch}{1.10}
\begin{tabularx}{\columnwidth}{@{}>{\raggedright\arraybackslash}Xcc@{}}
\toprule
Configuration &
\shortstack{POS error\\(m) $\downarrow$} &
\shortstack{HAS PCA\\(\%) $\uparrow$} \\
\midrule

Column path + cosine score
+ size-weighted fusion &
\ResultWithSD{2.106}{ablation.column.pos} &
\ResultWithSD{97.640}{ablation.column.has} \\

Row path + cosine score
+ size-weighted fusion &
\ResultWithSD{1.988}{ablation.row.pos} &
\ResultWithSD{98.120}{ablation.row.has} \\

Row path + cosine score
+ support- and norm-weighted fusion &
\ResultWithSD{1.944}{ablation.norm.pos} &
\ResultWithSD{98.410}{ablation.norm.has} \\

Row path + Laplacian score
+ size-weighted fusion &
\ResultWithSD{1.916}{ablation.lap.pos} &
\ResultWithSD{98.540}{ablation.lap.has} \\

\textbf{Full WiCoM-Lap} &
\textbf{\boldmath\ResultWithSD{1.872}{pos.wicom.12}} &
\textbf{\boldmath\ResultWithSD{98.790}{has.wicom.12}} \\

\bottomrule
\end{tabularx}
\end{table}

\subsection{CSI Component Ablation}
\label{subsec:ablation}

We examine the candidate direction, Laplacian penalty, and fusion rule
at $\kappa=12$, keeping the FT2 checkpoint, test samples, and
pre-attention insertion point fixed within each of the ten runs.
The column-path alternative joins vertically adjacent tokens, whereas
the row-path variant follows~\eqref{eq:row_path_edges}. Size-weighted
fusion retains $\sigma_i$ and disables the feature-norm factor, allowing
these components to be compared without further training.

Changing the candidate graph from columns to rows reduces POS error
from $2.106$ to $1.988$~m and raises HAS PCA from $97.640\%$ to
$98.120\%$ (Table~\ref{tab:csi_ablation}). With the row graph fixed,
support- and norm-weighted fusion yields $1.944$~m and $98.410\%$,
while adding the Laplacian penalty to size-weighted fusion gives
$1.916$~m and $98.540\%$. Combining both components produces the best
scores, $1.872$~m and $98.790\%$.

The row-path configurations provide a $2\times2$ comparison of the
Laplacian penalty and norm-weighted fusion. Relative to cosine scoring
with size-only fusion, the components reduce POS error by $0.072$ and
$0.044$~m separately; their combined reduction of $0.116$~m equals
the sum at the displayed precision. For HAS, the separate gains are
$0.420$ and $0.290$ points, and the combined gain of $0.670$ points is
$0.040$ points below their sum. Both components improve performance,
with an additive POS effect and a slightly sub-additive HAS effect
at the reported precision.

For these feature layouts, the ablation supports both row-directed
merging and the additional scoring and fusion terms. The Laplacian
penalty provides the larger individual improvement over the cosine-only,
size-weighted row-path baseline, while combining it with norm-weighted
fusion yields a further gain on both tasks.

\subsection{RF Component Ablation}
\label{subsec:rf_ablation}

Table~\ref{tab:rf_ablation} reports a $2\times2$ ablation of the RF
score terms and signalness-weighted fusion at $\kappa=12$. All
configurations use the same row-path graph, pre-attention placement,
support weighting, and feature-norm exponent $\alpha=1$. Disabling
the RF score terms sets $\lambda_{\mathrm{bg}}=\lambda_{\mathrm{bd}}=0$
in \eqref{eq:rf_score}, while disabling signalness-weighted fusion
sets $\beta=0$ in \eqref{eq:fusion_weight}. Enabled components use the
coefficients in Table~\ref{tab:hyperparameters}, with maximum
signalness propagation unchanged. Within each run, the configurations
share the adapted checkpoint and held-out test samples, with no
additional training.

\begin{table}[!t]
\caption{RF test-set ablation at $\kappa=12$: mean $\pm$ SD over
10 independent FT2 runs. All configurations use the row-path graph.}
\label{tab:rf_ablation}
\centering
\footnotesize
\setlength{\tabcolsep}{3pt}
\renewcommand{\arraystretch}{1.14}
\begin{tabularx}{\columnwidth}{@{}>{\raggedright\arraybackslash}Xccr@{}}
\toprule
Configuration & \shortstack{RF score\\terms} &
\shortstack{RF-aware\\fusion} & PCA (\%) $\uparrow$ \\
\midrule
Row-path control & Off & Off & \ResultWithSD{77.9}{ablation.rf.row} \\
Row path + score & On & Off & \ResultWithSD{78.8}{ablation.rf.score} \\
Row path + fusion & Off & On & \ResultWithSD{78.4}{ablation.rf.fusion} \\
\midrule
\textbf{Full Sig-WiCoM} & On & On &
\textbf{\boldmath\ResultWithSD{79.242}{rfs.wicom.12}} \\
\bottomrule
\end{tabularx}
\end{table}

The row-path control achieves
$77.9\%$ PCA. Adding the RF score
terms raises the mean to $78.8\%$, while signalness-weighted fusion
alone yields $78.4\%$, corresponding to gains of $0.9$ and $0.5$
percentage points. Full Sig-WiCoM reaches
$79.242\%$, approximately $1.34$ points
above the control and $0.44$ and $0.84$ points above the score-only
and fusion-only variants, respectively. RF-aware scoring provides the larger isolated gain, while
signalness-weighted fusion further improves accuracy once the RF
score terms are enabled. The combined gain is close to the sum of
the two isolated gains at the displayed precision. These results
show that incorporating signalness into both pair selection and
feature aggregation improves RF classification accuracy within the
row-path framework.

% \subsection{Qualitative Merge Visualization}
% \label{subsec:qualitative}

\begin{figure}[t]
 \centering
 \subfloat[Input CSI grid.]{\includegraphics[width=0.32\linewidth]{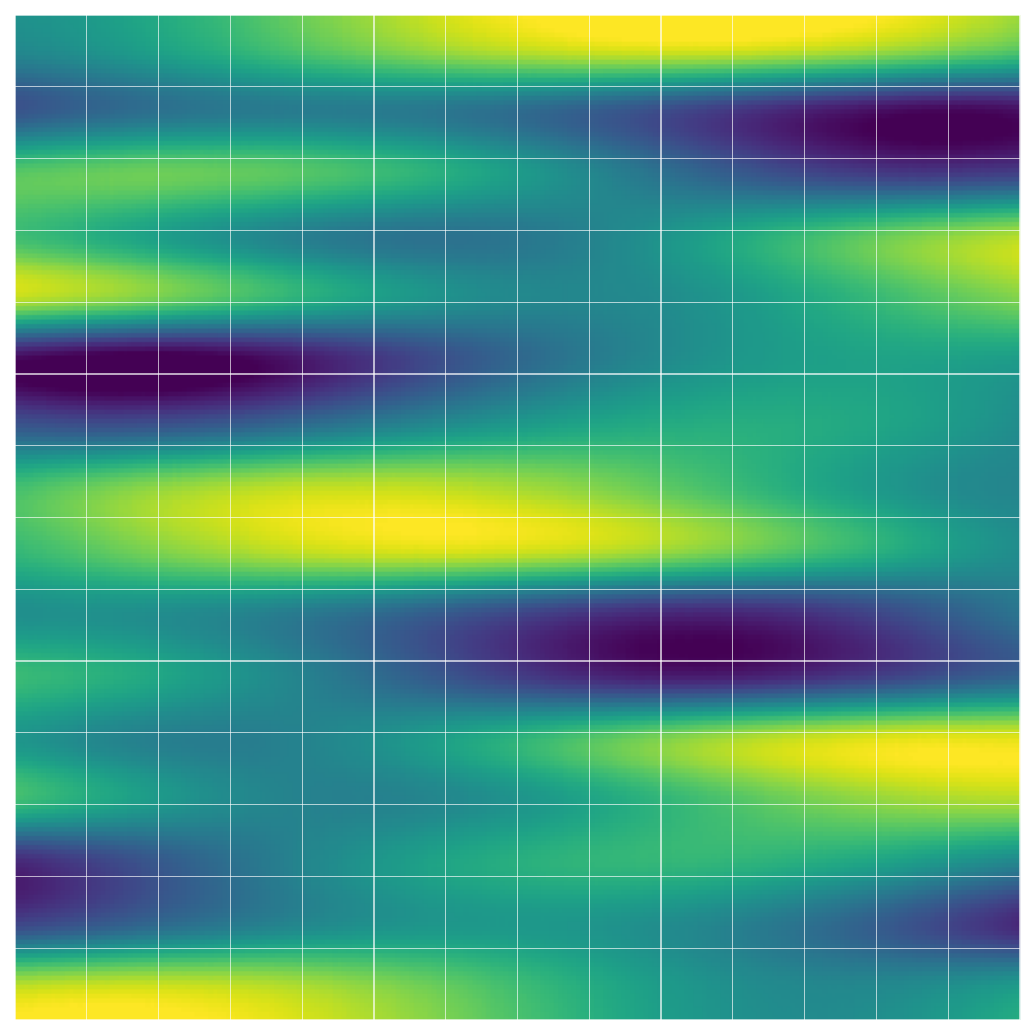}}\hfill\subfloat[Generic ToMe.]{\includegraphics[width=0.32\linewidth]{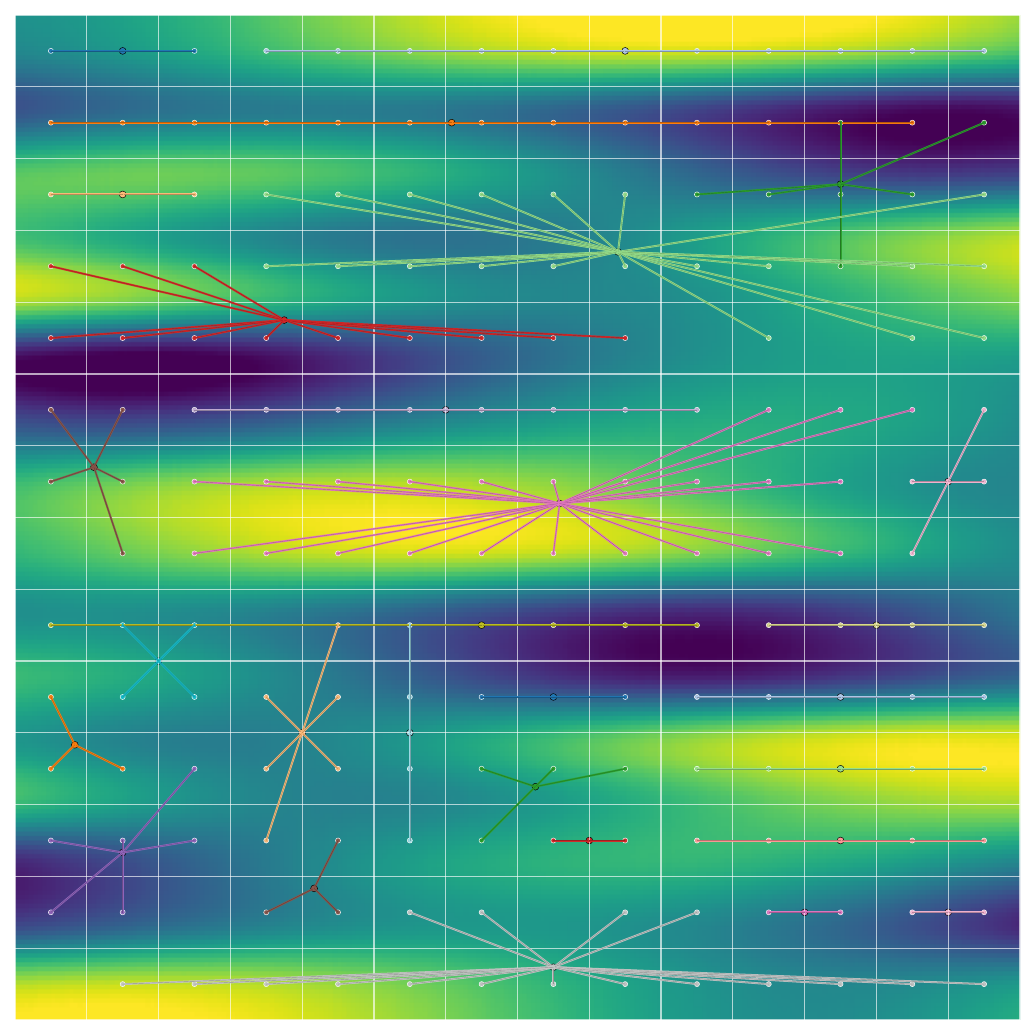}}\hfill\subfloat[WiCoM.]{\includegraphics[width=0.32\linewidth]{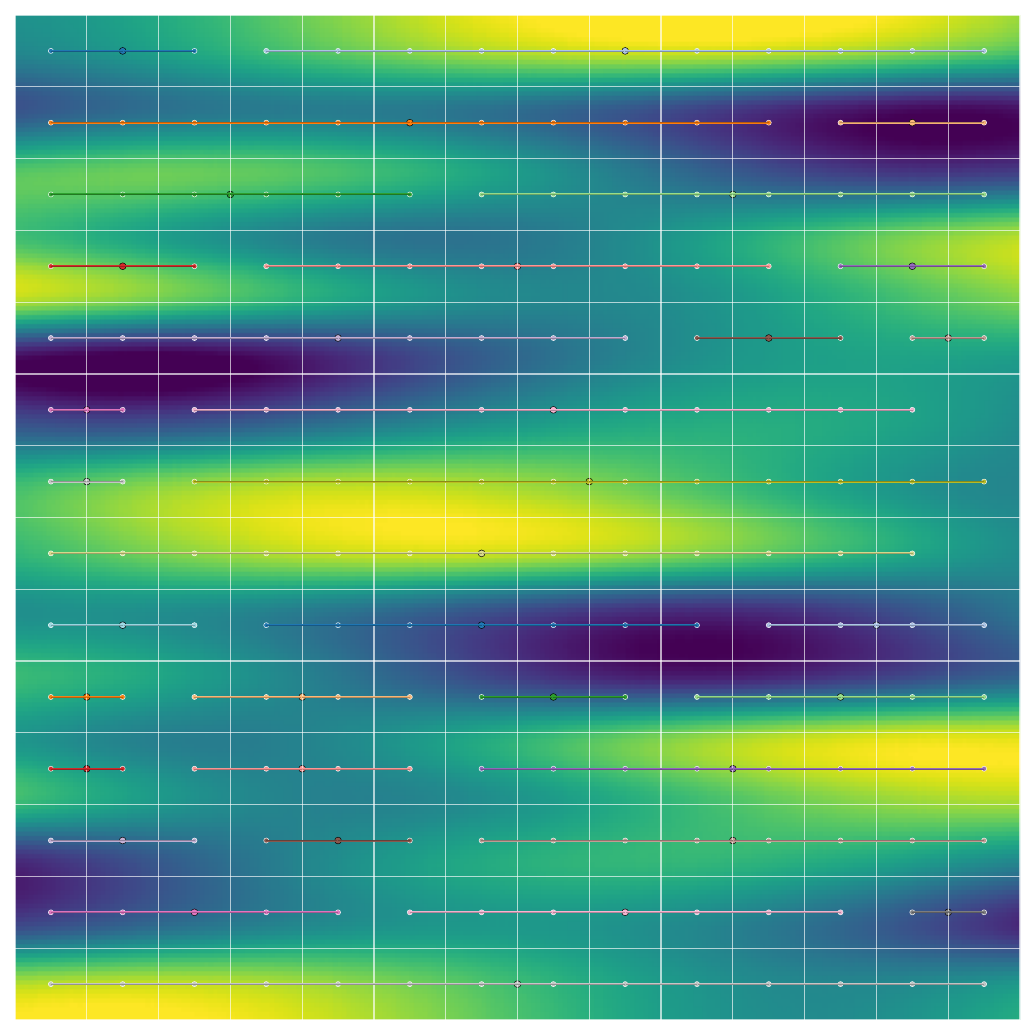}}
 \caption{Merge ancestry on a CSI feature grid. Connecting segments
identify groups of merged patches, with potentially disconnected supports
under ToMe and row-contiguous supports under WiCoM.}
 \label{fig:merge_visualization}
\end{figure}

\subsection{Discussion}
\label{subsec:discussion}

Qualitatively, Fig.~\ref{fig:merge_visualization} shows merge ancestry on a CSI feature
grid, with dots and connecting segments identifying groups of merged
patches. ToMe can join several sources to one destination, producing
nonlocal, hub-like groups, whereas WiCoM confines each group to a
contiguous interval within an original row. This contrast illustrates
the support structure established by
Proposition~\ref{prop:row_path_sparsity_closure}.

The results highlight the value of combining a structural constraint
with input-dependent merge preferences. In the CSI ablation,
neighborhood scoring and norm-weighted fusion improve on row-local
cosine matching. The RF ablation likewise shows gains from both
signal-aware scoring and signalness-weighted fusion, with their
combination achieving the highest mean PCA. Across both modalities,
scoring provides the larger isolated gain, while weighted aggregation
further improves the combined configuration. The RF intensity proxy
also makes the method sensitive to how waterfall images are rendered.

Pre-attention placement contributes to WiCoM's computational savings
by shortening the sequence before both sublayers. The comparisons
capture this placement together with candidate selection and fusion,
using shared checkpoints, held-out samples, and fixed merge settings
within each run. They characterize the specified inference
configurations at matched final token counts.

\section{Conclusion}
\label{sec:conclusion}

WiCoM enables training-free graph-structured
representation coarsening for efficient
transformer-based wireless foundation models.
Sparse row-path graphs constrain hierarchical
token contraction while preserving contiguous
original-patch support. Graph-Laplacian
neighborhood residuals guide CSI merging, while
intensity and contrast guide RF waterfall
merging. Across five merge budgets, the equal-weight
mean improvements over PiToMe on held-out test
sets are 0.139~m in POS error and 0.610 and
2.605 percentage points in HAS and RFS PCA.
At $\kappa=12$, WiCoM delivers approximately
34\% higher throughput than the full models
without additional training. These results
demonstrate the potential of measurement-graph
coarsening to reduce WFM inference computation
while retaining task-relevant information.
Future work will examine adaptive coarsening,
robustness across input representations, and
raw-IQ extensions.

% WiCoM reduces the inference cost of task-adapted WFMs by combining
% persistent row-path constraints with modality-specific scoring and
% weighted contraction before attention. Local neighborhood residuals
% guide CSI merging in WiCoM-Lap, while intensity and contrast guide RF
% waterfall merging in Sig-WiCoM. Across the five merge budgets, the equal-weight mean improvements over
% PiToMe on the held-out test sets are $0.139$~m in POS error and $0.610$
% and $2.605$ percentage points in HAS and RFS PCA. At $\kappa=12$, the
% proposed variants deliver approximately a 34\% increase in
% throughput compared to the full models without additional training. Together,
% these results demonstrate a better performance--throughput tradeoff
% than the evaluated baseline configurations, with the compression budget
% controlling the task-dependent loss relative to unmerged inference.
% CSI and RF ablations show that both modality-aware scoring and
% weighted fusion contribute to the observed accuracy gains.
% Future work will explore adaptive merge schedules, robustness across input
% representations, and raw-IQ extensions.

\FloatBarrier

\appendices
\section{Row-path Sparsity and Contiguous Merge Support}
\label{app:row_path}

\begin{proposition}[Row-path sparsity and closure]
\label{prop:row_path_sparsity_closure}
Starting from an $R\times S$ patch grid, repeated matching contractions
on~\eqref{eq:row_path_edges} preserve row membership and contiguous
original-column support. The graph at block $b$ has
$|\mathcal E_b|=n_b-R$ edges, and the reduced sequence contains at least
$R+1$ tokens including the class token.
\end{proposition}

\begin{IEEEproof}
For row $r$ at block $b$, write
$\mathcal S_{i_{r,t}}=\{r\}\times I_t$. We prove by induction that the
$I_t$ are nonempty integer intervals satisfying
\[
 \bigsqcup_{t=1}^{n_{b,r}} I_t=\{1,\ldots,S\},\qquad
 \max I_t+1=\min I_{t+1}\quad(t<n_{b,r}).
\]
Initially, $n_{0,r}=S$ and $I_t=\{t\}$. A selected edge joins
consecutive intervals, producing
\[
 I_t\cup I_{t+1}=\{\min I_t,\ldots,\max I_{t+1}\}.
\]
Disjoint matching edges produce disjoint unions, preserving the
partition and row membership after simultaneous contractions.

The metadata invariant is $\sigma_i=|\mathcal S_i|$ and
$\sigma_i\chi_i=\sum_{(\rho,c)\in\mathcal S_i}c$.
For $e=\{i,j\}$, the updates preserve it because
\[
 \begin{aligned}
 \widetilde\sigma_e&=\sigma_i+\sigma_j=|\mathcal S_i\cup\mathcal S_j|,\\
 \widetilde\sigma_e\widetilde\chi_e
 &=\sigma_i\chi_i+\sigma_j\chi_j
   =\sum_{(\rho,c)\in\mathcal S_i\cup\mathcal S_j}c.
 \end{aligned}
\]
For $i$ preceding $j$, positive support sizes give
$\chi_i<\widetilde\chi_e<\chi_j$, so sorting by centroid preserves
interval order. This completes the induction.

A matching contracts at most $\lfloor n_{b,r}/2\rfloor$ edges per
row. Consequently,
\[
 \begin{aligned}
 n_{b+1,r}&\geq\lceil n_{b,r}/2\rceil\geq1,\\
 |\mathcal E_b|&=\sum_{r=1}^{R}(n_{b,r}-1)=n_b-R,\\
 L_b&=1+\sum_{r=1}^{R}n_{b+1,r}\geq R+1.
 \end{aligned}
\]
\end{IEEEproof}

\section{Capped Greedy Matching Guarantee}
\label{app:matching}

\begin{proposition}[Capped greedy utility guarantee]
\label{prop:greedy_matching}
Let $\mathcal M_b^{\mathrm g}$ be the greedy matching and
$\mathcal M_b^{\star}$ an optimum of~\eqref{eq:matching_objective}.
For nonnegative utilities,
\begin{equation}
 \sum_{e\in\mathcal M_b^{\mathrm g}}u_e
 \geq\frac{1}{2}\sum_{e\in\mathcal M_b^{\star}}u_e.
 \label{eq:matching_bound}
\end{equation}
\end{proposition}

\begin{IEEEproof}
Fix block $b$ and suppress its index. Write
$\mathcal M^{\mathrm g}=\{g_1,\ldots,g_k\}$ in acceptance order, with
$u_{g_1}\geq\cdots\geq u_{g_k}\geq0$. When $k=0$, the cap is zero
or the candidate set is empty, and the bound holds immediately.
Assume $k\geq1$ and assign each optimal edge meeting a greedy edge
to the first such edge:
\[
 C_t=\left\{e\in\mathcal M^\star:
 \begin{array}{l}
 e\cap g_t\ne\varnothing,\\
 e\cap g_s=\varnothing\quad\text{for all }s<t
 \end{array}\right\}.
\]
Set $c_t=|C_t|$ and
$U=\mathcal M^\star\setminus\bigcup_{t=1}^{k}C_t$.
Because $\mathcal M^\star$ is a matching, each endpoint of $g_t$
belongs to at most one optimal edge. Moreover, an edge in $C_t$
cannot precede $g_t$ in the scan unless it is selected itself, since
no earlier accepted edge meets it. Hence
\[
 c_t\leq2,\qquad u_e\leq u_{g_t}\quad(e\in C_t).
\]
If $k<\kappa$, the scan exhausts the candidates and $U=\varnothing$.
If $k=\kappa$, every edge in $U$ is unprocessed and has utility at
most $u_{g_k}$, while $|\mathcal M^\star|\leq k$ gives
\[
 |U|=|\mathcal M^\star|-\sum_{t=1}^{k}c_t
 \leq\sum_{t=1}^{k}(2-c_t).
\]
This inequality also holds when $U=\varnothing$. Using
$u_{g_k}\leq u_{g_t}$ and $2-c_t\geq0$, both cases yield
\[
 \begin{aligned}
 \sum_{e\in\mathcal M^\star}u_e
 &\leq\sum_{t=1}^{k}c_tu_{g_t}+|U|u_{g_k}\\
 &\leq\sum_{t=1}^{k}\bigl[c_t+(2-c_t)\bigr]u_{g_t}\\
 &=2\sum_{t=1}^{k}u_{g_t}
 =2\sum_{e\in\mathcal M^{\mathrm g}}u_e.
 \end{aligned}
\]
This proves~\eqref{eq:matching_bound}.
\end{IEEEproof}

\section*{Acknowledgment}
This research was funded by the Intelligent Computing Networks and Sensing (ICONS) Centre, Khalifa University of Science and Technology (KU-ICONS).

\bibliographystyle{IEEEtran}
\bibliography{references}
\end{document}